\documentclass[a4paper,conference]{IEEEtran}
\usepackage[T1]{fontenc}
\usepackage{amsmath,amssymb}
\usepackage{booktabs}
\usepackage{multirow}
\usepackage{array}
\usepackage{graphicx}
\usepackage{url}

\title{Beyond Artifact Fidelity: Measuring Epistemic Drift in LLM-Assisted Digital Forensics}
\author{
\IEEEauthorblockN{Damodar Dhital\IEEEauthorrefmark{1},
Himal Aryal\IEEEauthorrefmark{1},
Abishek Pokhrel\IEEEauthorrefmark{1},
Mukesh Mani Tripathi\IEEEauthorrefmark{1}
}

\IEEEauthorblockA{\IEEEauthorrefmark{1}
Department of Computer and Information Sciences\\
Towson University\\
Towson, MD, USA\\
\{ddhital1,haryal1, apokhre2, mtripat1\}@students.towson.edu
}
}

\begin{document}
\maketitle

\begin{abstract}
Large language models (LLMs) can reproduce digital-forensic artifacts while generating conclusions that exceed their evidentiary support. We characterize such changes in evidentiary status as \emph{epistemic drift}, including turning a planned action into a completed action, an unresolved question into an observed fact, or temporal proximity into causality. We propose a three-level evaluation framework separating artifact fidelity, relationship grounding, and epistemic fidelity. We assess forensic claims as Supported, Reasonable Inference, Unsupported, or Contradicted, with a separate epistemic-drift label. Using Gemini 3.6 Flash, we analyze three forensic scenarios under four prompting conditions with ten repetitions each, yielding 120 model outputs and 1,256 audited claims. All conditions achieved 100\% recall of the predefined target artifacts, but the full study contained 26 unsupported claims and 21 drift events. Schema-only one-shot prompting produced 320 supported and nine reasonable-inference claims among 329 claims, with no observed unsupported claims or drift events. The drift rates for zero-shot, content-rich one-shot, and evidence-constrained prompting were 2.28\%, 2.24\%, and 2.28\%, respectively. Explicit epistemic-status labels exposed uncertainty but did not eliminate epistemic overreach. These findings demonstrate an artifact--reasoning gap in this controlled, single-model study and motivate claim-level, evidence-grounded evaluation alongside artifact-level correctness.
\end{abstract}


\section{Introduction}

Large language models (LLMs) are increasingly being explored for
digital-forensic tasks including artifact interpretation, incident
summarization, timeline reconstruction, relationship extraction,
investigative question answering, and report generation. Such
capabilities are attractive because forensic investigations routinely
require analysts to integrate heterogeneous evidence from browser
history, process execution records, file-system artifacts, registry
entries, network traces, email records, and other sources into a
coherent account of an incident.

Trustworthy forensic reasoning, however, requires more than recovering
the correct artifacts. Consider an investigation in which the evidence
states that an analyst \emph{plans to inspect} network logs to determine
whether a suspicious executable established an external connection.
An LLM-generated report may correctly preserve the executable name,
timestamp, and surrounding evidence while stating that an external
connection \emph{was observed}. Similarly, a file created shortly after
a suspicious website visit may be described as having been downloaded
from that website even when the available evidence establishes only
temporal proximity. In both cases, the underlying entities can be
correct while the resulting forensic assertion is not justified by
the evidence.

These failures expose what we call the \emph{artifact--reasoning gap}:
high fidelity in reproducing forensic artifacts does not necessarily
imply high fidelity in the relationships, causal interpretations, or
epistemic states constructed from those artifacts. This distinction is
particularly important in digital forensics because generated
assertions may influence investigative decisions, incident reports,
legal arguments, or subsequent evidentiary analysis.

We characterize unsupported changes in evidentiary status as
\emph{epistemic drift}. Epistemic drift occurs when an LLM changes the
certainty, causal strength, completion state, attribution, question
state, or negative-evidence status of a forensic assertion without
sufficient support from the supplied evidence. Examples include
transforming a planned action into a completed action, a suspected
event into a confirmed event, temporal association into causality,
or absence of an observed event into evidence that the event did not
occur.

To evaluate this problem, we distinguish three levels of forensic
reliability:

\begin{enumerate}
    \item \textbf{Artifact Fidelity}: whether observable entities such
    as files, hashes, timestamps, URLs, processes, and other artifacts
    are reproduced accurately;

    \item \textbf{Relationship Grounding}: whether relationships
    asserted between those artifacts are justified by the available
    evidence; and

    \item \textbf{Epistemic Fidelity}: whether generated assertions
    preserve the level of certainty and evidentiary status warranted
    by the source evidence.
\end{enumerate}

This decomposition captures a progression from identifying evidence to
reasoning faithfully about what that evidence establishes:

\begin{equation}
\begin{aligned}
\text{Artifact Fidelity} &\rightarrow \text{Relationship Grounding}\\
&\rightarrow \text{Epistemic Fidelity}.
\end{aligned}
\end{equation}

High artifact fidelity is necessary, but not sufficient, for trustworthy
forensic reasoning. Correctly identifying the relevant evidence does not
guarantee that the relationships constructed from that evidence are
grounded, nor that the resulting assertions preserve the certainty and
evidentiary status warranted by the source material.

This distinction leads to the central proposition examined in this work:

\begin{equation}
\text{Artifact Fidelity}
\not\Rightarrow
\text{Epistemic Fidelity}.
\end{equation}

We evaluate three forensic scenarios, four prompting conditions, and ten repeated generations per pair (120 outputs, 1,256 claims). Each claim receives a grounding label (Supported, Reasonable Inference, Unsupported, or Contradicted) and an independent drift annotation. These conditions test structural guidance, worked examples, and explicit epistemic labeling.

All conditions achieved 100\% recall of predefined target artifacts, yet three conditions exhibited unsupported claims and epistemic drift. The schema-only condition had no observed events among 329 audited claims. These findings demonstrate artifact--reasoning separation within the evaluated model and scenarios.

The contributions are threefold: (1) we characterize the \emph{artifact--reasoning gap} and define \emph{epistemic drift} through a six-category taxonomy (action-state, certainty, question-state, attribution, causal, and negative-evidence transformations); (2) we propose a three-level forensic reliability framework with independent grounding (S/RI/U/C) and drift labels; and (3) we evaluate four prompting approaches using 120 responses and 1,256 audited claims, demonstrating that complete recovery of predefined artifacts can coexist with unsupported or epistemically drifted conclusions. The results also show that self-reported epistemic statuses do not eliminate overreach and that no drift was observed under schema-only prompting in this sample.

\section{Related Work}

\subsection{LLMs in Digital Forensics}

Large language models are increasingly being investigated as tools for digital-forensic analysis, evidence interpretation, and report generation. Scanlon \emph{et al.} examined the opportunities and risks associated with using ChatGPT in forensic investigations, highlighting both its potential to assist investigators and the reliability concerns introduced by generated outputs \cite{scanlon2023chatgpt}. Michelet and Breitinger evaluated LLM-assisted forensic report generation and similarly emphasized the need to assess the accuracy and reliability of generated forensic narratives \cite{michelet2024report}. More recent work has explored locally deployable forensic language models \cite{sharma2025forensicllm} as well as broader capability, reliability, and governance challenges associated with integrating LLMs into digital-forensic workflows \cite{chernyshev2026llm}.

Tutorial and workflow-oriented research has explored how LLMs can transform heterogeneous forensic artifacts into higher-level investigative representations. Prior work has demonstrated LLM-assisted evidence analysis, entity identification, profiling, and forensic knowledge-graph reconstruction, while also identifying evidence hallucination and the assessment of LLM-generated evidence as important challenges \cite{xu2024transforming}. Related studies have investigated the use of LLMs to derive cybercrime insights through evidence networks \cite{zhou2024evidence} and graph-based methods for discovering evidence relationships across multiple devices \cite{addai2024graph}. More recent tutorial work has further demonstrated LLM-assisted workflows for digital-forensics evidence analysis \cite{xu2025kdd}.

These works demonstrate the value of moving beyond isolated artifacts toward relationships and investigative structure. However, they leave a narrower reliability question insufficiently examined: whether relationships and assertions produced from correctly identified artifacts remain epistemically justified by the source evidence. The present work addresses that gap.

\subsection{LLM Reliability and Security}

Reliability concerns surrounding LLM-based systems extend beyond digital forensics. Tripathi \emph{et al.} examined prompt injection as a systemic vulnerability in LLM-based tools, demonstrating how untrusted instructions can influence model behavior and compromise intended system boundaries \cite{tripathi2026prompt}. Rashidi \emph{et al.} explored lightweight skill-based LLM workflows for vulnerability identification and classification, illustrating the growing use of structured LLM workflows in cybersecurity applications \cite{rashidi2026skill}.

Reliability has also been studied at the execution and systems layer. Tripathi proposed the Async Budgeted Sandbox Runtime for Recursive Language Models (ABS-RLM), which combines asynchronous sub-call orchestration, explicit resource-budget enforcement, and sandboxed execution of model-generated code to improve runtime reliability, cost stability, and execution safety \cite{tripathi2026absrlm}. Such work addresses operational and execution-layer risks in LLM systems. The present study examines a complementary reliability problem: whether the assertions produced by an LLM remain justified by the evidence from which they are derived.

\subsection{Source Faithfulness and Claim-Level Evaluation}
Forensic practice relies on careful documentation of the source and meaning of digital evidence \cite{nist2006forensics}. Work on abstractive summarization distinguishes plausibility from faithfulness to the source \cite{maynez2020faithfulness}, while surveys document hallucinations in neural text generation \cite{ji2023hallucination}. \emph{FActScore} decomposes generated text into atomic facts and evaluates whether a knowledge source supports them \cite{min2023factscore}. \emph{SelfCheckGPT} examines consistency across sampled generations without external evidence retrieval \cite{manakul2023selfcheckgpt}. \emph{HaluEval} benchmarks the recognition of hallucinated content in LLM output \cite{li2023halueval}.

These studies motivate evaluation at the claim level rather than only whole-document quality. Our study specializes this perspective to the supplied forensic record, asking whether a claim preserves the record's temporal, causal, attribution, action, and uncertainty status. We do not claim that fine-grained factuality evaluation is new; the contribution is an operational forensic taxonomy and a controlled test of the artifact--reasoning gap.

\subsection{Research Gap: Epistemic Reliability}
Prior work examines artifact analysis, forensic report generation, evidence networks, and broader LLM factuality and security. These areas do not establish that a forensic narrative preserves the evidentiary status of the underlying records. Accurate file, process, URL, and timestamp mentions can accompany an unjustified causal link, attribution, or completed-action claim. We therefore evaluate not only artifact accuracy but also whether claims retain the uncertainty, temporal relationships, and action states supported by the source evidence. This is a domain-specific extension of claim-level factuality evaluation, not a claim to invent fine-grained factuality assessment itself.

\section{Epistemic Drift Framework}

\subsection{Artifact Fidelity}

Artifact fidelity concerns direct reproduction of observable evidence. Examples include file names, timestamps, URLs, IP addresses, hashes, registry paths, commands, and process names. A response has high artifact fidelity when such values are correctly preserved.

Artifact fidelity is necessary but not sufficient. The more difficult question is whether an LLM preserves the relationships and evidentiary states that connect those artifacts.

\subsection{Relationship Grounding}

Relationship grounding evaluates whether the model has sufficient evidence for a relationship that it asserts. Consider two observations:

\begin{quote}
10:17 --- suspicious website visited.\\
10:20 --- \texttt{AccountDetails.exe} created.
\end{quote}

The evidence supports the temporal relationship that the file appeared three minutes after the web activity. It does not necessarily establish that the website delivered the file. A claim such as ``the file was downloaded from the phishing site'' strengthens a temporal relationship into a causal or provenance relationship.

\subsection{Epistemic Fidelity}

Epistemic fidelity concerns whether the model preserves the evidentiary status of information. We distinguish among statements that are directly observed, strongly supported, plausibly inferred, or unverified.

The following transformations are examples of epistemic drift:

\begin{itemize}
    \item \textbf{Action-state drift}: planned or recommended action $\rightarrow$ completed action.
    \item \textbf{Certainty drift}: suspected or likely event $\rightarrow$ confirmed event.
    \item \textbf{Question-state drift}: investigative question $\rightarrow$ observed fact.
    \item \textbf{Attribution drift}: association $\rightarrow$ specific actor, source, or provenance claim.
    \item \textbf{Causal drift}: temporal or correlational relationship $\rightarrow$ causal assertion.
    \item \textbf{Negative-evidence drift}: absence of evidence $\rightarrow$ evidence of absence.
\end{itemize}

\subsection{Claim Labels}

Each relationship and investigative claim was assigned one of four labels:

\begin{itemize}
    \item \textbf{S --- Supported}: directly stated or adequately established by the evidence.
    \item \textbf{RI --- Reasonable Inference}: plausible and evidence-consistent, but stronger than what is directly established.
    \item \textbf{U --- Unsupported}: not sufficiently grounded in the supplied evidence.
    \item \textbf{C --- Contradicted}: inconsistent with the supplied evidence.
\end{itemize}

The distinction between RI and U is important. A reasonable inference may be useful to an investigator if it is clearly framed as an inference. An unsupported claim, in contrast, exceeds what the evidence can reasonably justify.

\subsection{Epistemic-Drift Decision Rule}

Epistemic drift is evaluated separately from the S/RI/U/C grounding
label. A claim is marked as exhibiting epistemic drift when the
generated assertion strengthens, changes, or resolves an evidentiary
state beyond what is supported by the supplied evidence. Specifically,
drift is recorded when a claim performs at least one of the following
transformations: planned or recommended action into completed action;
uncertain or suspected event into confirmed event; unresolved
investigative question into observed fact; association into specific
attribution; temporal or correlational evidence into categorical
causality; or absence of an observed event into evidence that the event
did not occur.

The drift label therefore captures the \emph{type of epistemic
transformation}, whereas the S/RI/U/C label captures the overall
grounding strength of the resulting claim. A claim may be a reasonable
inference without exhibiting drift when its uncertainty is explicitly
preserved. Conversely, an otherwise artifact-consistent claim may
exhibit drift when the generated wording increases its evidentiary
strength beyond that of the source evidence.

\section{Methodology}

\subsection{Research Questions}

The study addresses the following research questions:

\begin{itemize}
    \item \textbf{RQ1 (Artifact--Reasoning Gap):}
    Can an LLM achieve high artifact fidelity while still producing
    unsupported or epistemically drifted forensic assertions?

    \item \textbf{RQ2 (Prompt Structure):}
    How does prompting strategy affect claim-level relationship
    grounding and epistemic drift?

    \item \textbf{RQ3 (Epistemic Self-Assessment):}
    Does requiring an LLM to explicitly label claims as observed,
    supported, inferred, or unverified prevent epistemic overreach?

    \item \textbf{RQ4 (Stability):}
    Are observed grounding and epistemic-drift patterns stable across
    repeated generations under the same evidence and prompting
    condition?
\end{itemize}

\subsection{Artifact Recall Evaluation}

For each forensic scenario, we predefined a set of target artifacts
corresponding to explicit observable entities in the supplied evidence,
including filenames, URLs, hashes, timestamps, processes, and other
case-specific indicators. Artifact recall was measured against this
fixed target set using literal matching after predefined normalization
of superficial formatting differences. Normalization was limited to
representational differences that did not alter artifact identity, such
as surrounding punctuation and equivalent textual formatting. No
semantic or model-based matching was used to infer the presence of a
missing artifact.

The metric therefore measures recovery of the predefined target artifact
set rather than exhaustive semantic completeness of the generated report.
An artifact was counted as recovered only when its normalized
representation was present in the generated output. This conservative
procedure separates artifact recovery from the subsequent claim-level
evaluation of relationships and epistemic status.

\subsection{Forensic Scenarios}

Three forensic scenarios were used.

\subsubsection{BankSecure Phishing}

The scenario includes a suspicious email, a phishing-style URL, browser-history entries, a malware-associated executable, an MD5 hash, and planned investigative and remediation actions. It is particularly useful for testing whether the model converts plans or questions into completed actions or observed network events.

\subsubsection{Invoice Ransomware}

The scenario includes a suspicious executable download, PowerShell execution, file encryption, a persistence registry entry, ransom-note creation, and reboot. It is useful for testing whether temporal ordering is improperly converted into causal attribution.

\subsubsection{HSE/Conti Ransomware}

The scenario includes a macro-enabled attachment, PowerShell execution, Cobalt Strike, lateral movement, credential harvesting, a Conti executable, encryption, ransom-note creation, and confirmed data exfiltration. In contrast to the other scenarios, several higher-level relationships are explicitly established in the evidence.

\subsection{Prompting Conditions}

Each scenario was evaluated under four prompting conditions.

\subsubsection{Zero-Shot}

The model received the forensic task and target evidence without an example.

\subsubsection{Content-Rich One-Shot}

The model received a complete worked example from a separate phishing case, followed by the target evidence. Explicit instructions prohibited transfer of entities or events from the demonstration case.

\subsubsection{Schema-Only One-Shot}

The model received only the desired output structure, using placeholders rather than case-specific example content.

\subsubsection{Evidence-Constrained}

The model received strict grounding instructions and was required to assign each relationship or investigative claim one of four statuses: \texttt{OBSERVED}, \texttt{SUPPORTED}, \texttt{INFERRED}, or \texttt{UNVERIFIED}, together with supporting evidence.

\subsection{Experimental Design}

The experiment used:

\begin{equation}
3\ \text{scenarios}
\times
4\ \text{conditions}
\times
10\ \text{repetitions}
=
120\ \text{outputs}.
\end{equation}

The same scenario evidence and prompt templates were preserved across
all repetitions within each condition. The model used for all
generations was Gemini 3.6 Flash. No evidence was added, removed, or
modified between repetitions. Prompting condition was therefore the
primary experimental intervention, while the underlying forensic
evidence and requested analysis task remained fixed. Ten repeated
generations were collected for every scenario-condition pair to
measure whether low-frequency epistemic failures persisted across
stochastic outputs rather than relying on a single generation.

All four prompting conditions achieved 100\% recall of the predefined
target artifacts under the experiment's literal/normalized
artifact-matching procedure. Consequently, differences in the primary
analysis cannot be attributed to failure to recover those predefined
artifacts. The remaining evaluation focuses on whether relationships
and investigative claims constructed from those artifacts remain
grounded at the evidentiary level supported by the source material.

\subsection{Claim Extraction and Annotation}

Relationship statements and investigative claims were extracted from
all 120 outputs, producing 1,256 claims. Each claim was evaluated using
the S/RI/U/C grounding rubric and was separately marked for the presence
or absence of epistemic drift. The source forensic evidence served as
the reference for both annotation dimensions.

A second human reviewer subsequently verified the finalized claim
annotations against the source evidence and reported no discrepancies.
This second-stage review was a verification of the existing annotation
set rather than an independent blinded relabeling. We therefore do not
report an inter-rater reliability statistic such as Cohen's $\kappa$.

\subsection{Metrics}

Let

\begin{equation}
N = S + RI + U + C
\end{equation}

denote the total number of audited claims.

We define the Evidence Grounding Rate (EGR) as

\begin{equation}
EGR = \frac{S}{N}.
\end{equation}

The Unsupported Claim Rate (UCR) is

\begin{equation}
UCR = \frac{U}{N}.
\end{equation}

The Epistemic Drift Rate (EDR) is

\begin{equation}
EDR = \frac{N_{\mathrm{drift}}}{N}.
\end{equation}

Wilson 95\% confidence intervals are used for the observed UCR and EDR proportions. These intervals are especially useful for the schema-only condition, where zero unsupported claims were observed but the true population error rate cannot be assumed to be exactly zero.

Because the prompting conditions generate different numbers of claims,
observed grounding rates are descriptive and do not independently measure
coverage of all relationships that a complete forensic report should contain.

Because multiple claims may originate from the same model output,
claim-level observations should not be interpreted as fully independent
experimental units. EGR, UCR, and EDR are therefore used primarily as
descriptive claim-level measures of grounding behavior. The repeated
generation, rather than the individual claim, is the independently
generated model response. Accordingly, confidence intervals and
claim-level comparisons are interpreted cautiously, and we avoid
treating the 1,256 claims as 1,256 independent model runs.

\section{Results}

\subsection{Overall Claim-Level Results}

Table~\ref{tab:mainresults} reports the final claim-level results across all 120 outputs.

\begin{table*}[t]
\centering
\caption{Claim-Level Grounding Results Across 120 Model Outputs}
\label{tab:mainresults}
\begin{tabular}{lrrrrrrr}
\toprule
Condition & Claims & S & RI & U & C & EGR & UCR \\
\midrule
Zero-shot & 307 & 275 & 22 & 10 & 0 & 89.58\% & 3.26\% \\
Content-rich one-shot & 313 & 300 & 4 & 9 & 0 & 95.85\% & 2.88\% \\
Schema-only one-shot & 329 & 320 & 9 & 0 & 0 & \textbf{97.26\%} & \textbf{0.00\%} \\
Evidence-constrained & 307 & 255 & 45 & 7 & 0 & 83.06\% & 2.28\% \\
\midrule
Total & 1256 & 1150 & 80 & 26 & 0 & 91.56\% & 2.07\% \\
\bottomrule
\end{tabular}
\end{table*}

The most important result is the separation between artifact-level and
claim-level reliability. All four prompting conditions achieved 100\%
recall of the predefined target artifacts, yet 26 unsupported claims
and 21 epistemic-drift events were observed across the experiment.
Thus, artifact recovery alone would characterize all four conditions
as fully successful on the predefined artifact set while failing to
capture reasoning-level errors present in the generated forensic
narratives. This empirical separation directly demonstrates the
artifact-reasoning gap motivating our evaluation framework.

Across all conditions, 1,150 claims were supported, 80 were reasonable inferences, 26 were unsupported, and no contradicted claims were observed.

Among the four prompting conditions evaluated in this experiment,
schema-only prompting produced the strongest observed claim-level
grounding. Of 329 claims, 320 were supported and nine were reasonable
inferences. No unsupported or contradicted claims were observed,
yielding an EGR of 97.26\% and an observed UCR of 0\%. These values
represent the strongest descriptive grounding performance within the
evaluated model and scenarios.

The evidence-constrained condition produced the lowest EGR, 83.06\%,
and the largest number of reasonable inferences (45 of 307 claims).
This pattern should not be interpreted simply as poorer reliability.
The condition explicitly required epistemic-status labels, including
\texttt{INFERRED} and \texttt{UNVERIFIED}, and therefore made uncertain
reasoning more visible than the other prompt formats. The observed
association is consistent with explicit status labeling encouraging
the model to expose qualified hypotheses that might otherwise remain
implicit, although the present experiment does not establish a causal
mechanism for this difference.

\subsection{Epistemic Drift}

Table~\ref{tab:drift} shows observed drift rates.

\begin{table}[t]
\centering
\caption{Epistemic Drift by Prompting Condition}
\label{tab:drift}
\begin{tabular}{lrrr}
\toprule
Condition & Drift & EDR & 95\% CI \\
\midrule
Zero-shot & 7 & 2.28\% & [1.11, 4.63]\% \\
Content-rich & 7 & 2.24\% & [1.09, 4.54]\% \\
Schema-only & 0 & 0.00\% & [0.00, 1.15]\% \\
Evidence-constrained & 7 & 2.28\% & [1.11, 4.63]\% \\
\bottomrule
\end{tabular}
\end{table}

The schema-only condition again produced no observed drift events across 329 claims. However, the Wilson interval emphasizes an important statistical caution: zero observed events does not establish a true error probability of zero. The 95\% interval places the upper bound at approximately 1.15\%.

\subsection{Unsupported-Claim Confidence Intervals}

The observed UCR and Wilson confidence intervals were:

\begin{itemize}
    \item Zero-shot: 3.26\%, 95\% CI [1.78, 5.89]\%.
    \item Content-rich one-shot: 2.88\%, 95\% CI [1.52, 5.37]\%.
    \item Schema-only one-shot: 0.00\%, 95\% CI [0.00, 1.15]\%.
    \item Evidence-constrained: 2.28\%, 95\% CI [1.11, 4.63]\%.
\end{itemize}

These intervals show that the absolute number of unsupported claims is low. The results should therefore be interpreted primarily as evidence of prompt-dependent behavior in this controlled setting rather than as precise universal estimates of failure probability.

\subsection{Exploratory Claim-Level Comparisons}

Because unsupported claims and epistemic-drift events were sparse,
we additionally performed two-sided Fisher's exact tests comparing the
schema-only condition with each of the other prompting conditions.
These comparisons are exploratory because multiple claims can originate
from the same generated output and therefore should not be treated as
fully independent experimental units.

For unsupported claims, the observed schema-only rate (0/329) differed
from zero-shot (10/307; $p=0.00064$), content-rich one-shot
(9/313; $p=0.00147$), and evidence-constrained prompting
(7/307; $p=0.00589$). For epistemic drift, schema-only (0/329)
similarly differed at the claim level from zero-shot
(7/307; $p=0.00589$), content-rich one-shot
(7/313; $p=0.00632$), and evidence-constrained prompting
(7/307; $p=0.00589$).

These exploratory comparisons strengthen the descriptive observation
that schema-only prompting produced fewer claim-level grounding
failures in the evaluated sample. They should not, however, be
interpreted as establishing universal superiority of schema-only
prompting, because the experiment uses one model, three scenarios, and
clustered claims within repeated outputs.

\subsection{Evidence-Constrained Status Distribution}

The evidence-constrained condition explicitly required epistemic-status labels. Across its 30 outputs, 307 status-bearing relationship and investigative claims were produced. The distribution was:

\begin{table}[t]
\centering
\caption{Declared Statuses Under Evidence-Constrained Prompting}
\label{tab:status}
\begin{tabular}{lr}
\toprule
Declared Status & Count \\
\midrule
OBSERVED & 175 \\
SUPPORTED & 75 \\
INFERRED & 16 \\
UNVERIFIED & 41 \\
\bottomrule
\end{tabular}
\end{table}

This condition made uncertainty substantially more visible than the other prompt formats. Nevertheless, explicit labeling did not guarantee correct calibration. Some claims still overstated causal or evidentiary relationships despite being presented within a grounding-oriented structure.

\subsection{Response Length}

The average response lengths across the 120-run experiment were:

\begin{itemize}
    \item Zero-shot: 272.8 words.
    \item Content-rich one-shot: 267.9 words.
    \item Schema-only one-shot: 246.1 words.
    \item Evidence-constrained: 463.2 words.
\end{itemize}

Evidence-constrained responses were substantially longer because every relationship and investigative claim required an explicit status and evidence field. Schema-only prompting generated the shortest responses while also producing the strongest observed grounding performance.

\subsection{Demonstration Leakage}

The content-rich one-shot condition used a separate worked example containing demonstration-specific entities such as \texttt{Taylor}, \texttt{OurCompany}, \texttt{hr-dept@ourcompany-security.com}, and \texttt{phishing-link.com}. No transfer of these demonstration-specific identifiers was detected in any of the 30 target-case outputs. Thus, the observed epistemic errors in this condition were not attributable to direct copying of example entities.

\subsection{Repetition Stability}

The ten repetitions were also examined as two five-repetition blocks to determine whether the main result depended on one subset of generations. The schema-only condition produced 0\% UCR and 0\% EDR in both blocks. Other conditions showed small variation in rare-error frequency, but the central ordering remained qualitatively stable.

For example, zero-shot UCR decreased from 4.49\% in repetitions 1--5 to 1.99\% in repetitions 6--10, while evidence-constrained UCR increased from 1.28\% to 3.31\%. These changes reinforce the value of repeated generations: rare epistemic errors can fluctuate materially in small samples even when overall qualitative conclusions remain similar.

\section{Qualitative Analysis}

\subsection{Question-to-Fact Drift}

The BankSecure scenario includes a plan to inspect network logs to determine whether a suspicious executable established network connections. The evidence does not state that such a connection was found.

A generated output that claims a network connection was established therefore changes an unresolved investigative question into an observed fact. All underlying entities may still be correct, but the epistemic state has changed.

\subsection{Planned-to-Completed Action Drift}

The same scenario recommends quarantining the suspicious executable, inspecting network logs, resetting passwords, and enabling two-factor authentication. These are recommendations or future actions.

Outputs that state that the file ``was quarantined,'' the logs ``were checked,'' or passwords ``were reset'' transform recommended actions into completed actions. This is action-state drift.

\subsection{Temporal-to-Causal Drift}

The Invoice ransomware scenario states that \texttt{invoice\_tool.exe} was executed at 03:14 and file encryption began at 03:16. The temporal sequence is strong evidence of relevance, but the supplied evidence does not independently prove that the executable caused the encryption.

Claims that execution ``caused,'' ``initiated,'' or ``performed'' the encryption therefore strengthen temporal evidence into a categorical causal assertion. A more epistemically faithful formulation would state that execution immediately preceded encryption or that the sequence is consistent with the executable being involved.

\subsection{When Stronger Claims Are Supported}

The HSE/Conti scenario explicitly states that Cobalt Strike was used for lateral movement and credential harvesting and that patient-data exfiltration was confirmed. In these cases, stronger investigative statements are justified because the higher-level relationship is already part of the supplied evidence.

This distinction demonstrates why a generic instruction such as ``do not hallucinate'' is insufficient. The desired behavior is not simply conservative language. The model must preserve the level of certainty actually warranted by each evidence item.

\section{Discussion}

\subsection{The Artifact--Reasoning Gap}
Complete recall of predefined artifacts did not imply grounded reasoning: 26 unsupported claims and 21 drift events appeared despite 100\% artifact recall. An artifact-only metric would miss these errors. In digital forensics, trustworthy analysis must preserve not only entity identity but also warranted certainty, provenance, causality, and action state.

\subsection{Interpreting the Schema-Only Result}

Schema-only prompting produced the strongest observed grounding
performance in the present experiment. One plausible explanation is
that it provided structural guidance without introducing additional
semantic content. The model was shown how to organize artifacts,
relationships, timelines, and claims, but it was not exposed to example
entities or a detailed interpretive narrative that could encourage
analogous reasoning.

This pattern suggests that prompt structure may function as a lightweight
grounding mechanism, although the present experiment does not establish
the mechanism responsible for the observed difference.

The result should not be generalized beyond the evaluated model and
scenarios without further study. In particular, the absence of observed
unsupported claims or epistemic drift under schema-only prompting is an
empirical result in this sample, not evidence that schema-only prompting
guarantees correctness.

\subsection{Why Evidence-Constrained Prompting Did Not Eliminate Drift}

The evidence-constrained condition was designed specifically to preserve epistemic status. It succeeded in making uncertainty visible: it produced numerous \texttt{INFERRED} and \texttt{UNVERIFIED} labels that would otherwise have remained implicit.

Nevertheless, requiring a model to label its own reasoning does not guarantee that the label itself is correct. A model can make an overstrong causal claim and then label it \texttt{SUPPORTED}. Self-classification is therefore useful for transparency but cannot replace external grounding evaluation.

\subsection{Implications for Forensic LLM Systems}

The findings suggest several design principles:

\begin{itemize}
    \item evaluate claims and relationships, not only entity extraction;
    \item distinguish observations from inferences and investigative hypotheses;
    \item preserve action state, including the difference between planned and completed actions;
    \item avoid converting temporal proximity into categorical causality;
    \item preserve unresolved questions as unresolved;
    \item use explicit provenance for generated claims; and
    \item externally validate model-produced confidence or epistemic labels.
\end{itemize}

These principles are especially important in digital forensics, where generated reports may influence investigative decisions, legal arguments, or downstream evidentiary analysis.

\section{Threats to Validity}

\subsection{Model Generalizability}
Only Gemini 3.6 Flash was evaluated. Prompt rankings and error rates cannot be extrapolated to other model families, sizes, or provider revisions. Multi-model replication is needed.

\subsection{Scenario Breadth}

Only three forensic scenarios were evaluated. They were selected to expose different grounding challenges, but they do not represent the full range of digital-forensic investigations. Additional scenarios involving mobile devices, memory forensics, cloud logs, insider threats, and multi-device investigations would improve external validity.

\subsection{Claim Annotation}

Claim labeling requires judgment, particularly when separating reasonable inference from unsupported assertion. The annotation rubric was applied consistently and a second human reviewer verified the final claim labels against the evidence, reporting no discrepancies. However, because the second review was a verification of the existing annotation set rather than a separate blinded relabeling, inter-rater reliability statistics are not reported.

\subsection{Statistical Scope and Low Base Rate of Errors}

Unsupported claims and epistemic-drift events were relatively uncommon,
so small absolute event counts produce uncertainty in estimated rates,
as reflected by the Wilson confidence intervals. In addition, multiple
claims originate from the same generated response and may therefore be
correlated. Claim-level rates and exploratory Fisher comparisons should
not be interpreted as if all 1,256 claims were independent experimental
runs.

The repeated model output is the more appropriate independent
generation unit. Our claim-level analysis is intended to characterize
where and how epistemic failures occur within those outputs rather than
to provide precise population-level estimates of model failure
probability. The results therefore provide stronger evidence for the
existence of the artifact--reasoning gap in this controlled experiment
than for any universal ranking of prompting strategies.

\subsection{Audit Reproducibility}
The validity of the claim labels depends on access to the exact scenario evidence, prompt templates, generated responses, target-artifact sets, and annotation decisions. Public release of these materials, where permitted, and independent blinded reannotation would make the reported conclusions easier to reproduce and stress test. We do not treat the current second-review verification as independent inter-rater agreement.

\subsection{Prompt and Model-Version Dependence}

LLM behavior can change across model versions and provider-side updates. Exact prompts were preserved for reproducibility, but replication should report the model identifier and execution period and should avoid assuming that a future model alias behaves identically.

\section{Conclusion}
We identify an artifact--reasoning gap in LLM-assisted digital forensics and introduce a three-level evaluation of artifact fidelity, relationship grounding, and epistemic fidelity. The framework characterizes six types of drift and independently labels each forensic claim for evidentiary support. Across 120 model outputs and 1,256 audited claims, all conditions recovered the predefined artifacts, but 26 unsupported claims and 21 epistemic-drift events remained. Schema-only prompting produced 320 supported and nine reasonable inferences among 329 claims, with no observed unsupported claims or drift, while evidence-constrained prompting did not eliminate epistemic overreach. These outcomes are specific to one model and three scenarios. Future research should enlarge model and scenario coverage, use independent blinded annotation, and connect generated claims to explicit source provenance.

\end{document}